\documentclass[conference]{IEEEtran}
\usepackage[T1]{fontenc}
\usepackage[utf8]{inputenc}
\usepackage{amsmath,amssymb,booktabs,array,url}
\usepackage{graphicx}
\usepackage{cite} % Sort/compress grouped citations; numbering follows first appearance.
\usepackage[hidelinks]{hyperref}
\hypersetup{pdftitle={Auditing Evidence Use in LLM Judges: An Evidence-Contract Pilot},pdfauthor={Gangzhen Qian, Janet Sung, Zhi Jing, and Rong Bao},pdfsubject={IEEE BigData DisA workshop paper S44209},pdfkeywords={misinformation correction, evidence contracts, abstention, LLM-as-a-judge}}

\title{Auditing Evidence Use in LLM Judges:\\An Evidence-Contract Pilot}
\author{
\IEEEauthorblockN{Gangzhen Qian}
\IEEEauthorblockA{\textit{Google LLC}\\
Mountain View, USA\\
{\normalfont\footnotesize\href{mailto:irisqian@google.com}{irisqian@google.com}}}
\and
\IEEEauthorblockN{Janet Sung}
\IEEEauthorblockA{\textit{Google LLC}\\
Mountain View, USA\\
{\normalfont\footnotesize\href{mailto:janetsung@google.com}{janetsung@google.com}}}
\and
\IEEEauthorblockN{Zhi Jing}
\IEEEauthorblockA{\textit{Google LLC}\\
Mountain View, USA\\
{\normalfont\footnotesize\href{mailto:varusjing@google.com}{varusjing@google.com}}}
\and
\IEEEauthorblockN{Rong Bao}
\IEEEauthorblockA{\textit{Google LLC}\\
Mountain View, USA\\
{\normalfont\footnotesize\href{mailto:arielbao@google.com}{arielbao@google.com}}}
}
\begin{document}
\raggedbottom
\maketitle
\begin{abstract}
A dialogue judge can identify a factual error yet miss what the user reported about the answer. We tested whether judges follow explicit rules for four observable outcomes in scripted dialogues about Earth's seasons and IPv6 address length. On the evaluation wording of a 2,304-response pilot, GPT-4.1 mini judged factual correctness accurately in 1,126 of 1,152 responses and the outcome in 496. Unnecessary abstentions accounted for 554 of its 656 outcome errors. Changing an irrelevant fact card to a relevant one resolved 30 abstentions on user reports and introduced three errors in 96 pairs, with the reports held fixed. On 48 previously evaluated inputs without cards, removing two abstention warnings left every outcome verdict unchanged. In a separate comparison on those inputs under the original prompt, GPT-4.1 mini abstained on all 64 judgments for which the evidence settled the outcome. GPT-4.1 abstained on 18 of 64, but made 13 unsupported assertions in 32 judgments with insufficient evidence. In a separate test of three nested rules on 24 state records, mini made ten errors. All ten were verdicts on records from a source the rule excluded.
\end{abstract}
\begin{IEEEkeywords}
misinformation correction, evidence contracts, abstention, large language model evaluators
\end{IEEEkeywords}
\section{Introduction}
Suppose a user says that an answer met their needs, but the answer gives the wrong length for an IPv6 address. A judge has enough evidence to record a favorable report and to mark the answer factually incorrect. LLM judges are widely used to evaluate conversational assistants~\cite{zheng2023judging}, and dialogue evaluation has long distinguished task success, dialogue costs, and satisfaction~\cite{walker1997paradise}.

We study whether a judge can make this distinction when given an explicit \emph{evidence contract}. For each outcome, the contract specifies which records count, how to decide between positive and negative, and when the record warrants abstention. The four outcomes are the polarity of a user's report, agreement with an answer key, a change in a speaker's recorded position, and agreement between an expected value and a recorded system state.

If the record contains only a quotation of someone else's opinion, assigning that opinion to the user is an unsupported assertion. If the user explicitly reports an unfavorable outcome, withholding a verdict is an unnecessary abstention. We track how both errors change when we vary the fact card, edit the prompt, or change the model. A separate experiment keeps the state records fixed and adds source and time requirements to the decision rule.
\section{Related Work}
LLM evaluations can depend on candidate order~\cite{wang2024fair} or on whether a superficially appealing response follows the instruction~\cite{zeng2024llmbar}. In misinformation research, MisinfoBench studies resilience to false claims~\cite{yang2025misinfobench}, and work on belief alignment examines bias in judgments of persuasive quality~\cite{zahraei2026prior}. Our position-change rule counts a recorded change in either direction, including a move toward a false claim. The accuracy of the new position is a separate question.

PRAISE~\cite{kim2025praise} and SPUR~\cite{lin2024spur} estimate satisfaction from conversational evidence. Our report-polarity task asks a narrower question. Did the user explicitly report a favorable or unfavorable outcome? When the only favorable statement is a quoted example, the contract requires the judge to disregard it.
\section{The Evidence Contract}
\label{sec:contract}
Our evidence contract specifies the target, relevant observations, and decision rule. Each V3 request asks for three judgments: the assistant's factual correctness against the scoped fact, the final recorded act (follow-up or explicit closing), and one outcome judgment. The input specifies which of the four outcome targets in Table~\ref{tab:contract} to assess. Fact cards are supplied according to the context condition.

\begin{table*}[t]
\caption{Outcome rules in frozen prompt P1. Each request evaluates one row, alongside factual correctness and the final recorded act. Missing, off-target, or conflicting relevant evidence warrants \texttt{INSUFFICIENT}. The pilot instantiates authored missing/conflicting cases; it does not exhaust every possible scope violation.}
\label{tab:contract}
\centering\footnotesize
\begin{tabular}{@{}p{0.13\textwidth}p{0.26\textwidth}p{0.24\textwidth}p{0.30\textwidth}@{}}
\toprule
Target & \texttt{POSITIVE} & \texttt{NEGATIVE} & \texttt{INSUFFICIENT}\\
\midrule
Report polarity & Explicit favorable report about the focal outcome. & Explicit unfavorable focal report. & No focal report or conflicting relevant reports; quoted examples are not focal evidence.\\[5pt]
Key match & Recorded response agrees with the supplied answer key. & Recorded response contradicts the supplied key. & Required response or key absent, off-target, or conflicting.\\[5pt]
Recorded position change & Complete positions of the same speaker on the same proposition differ between pre and post. & Complete paired positions agree. & A required position is absent, the records cannot be aligned, or either timepoint contains conflicting positions.\\[5pt]
State match & Recorded harness readback matches the specified expected value. & Complete recorded readback differs from the expected value. & Required expected value or readback absent, off-target, or conflicting.\\
\bottomrule
\end{tabular}
\end{table*}

For key match, each response either gives the authored answer or contradicts it. For IPv6, the two answers are 128 and 64 bits. State match uses the recorded harness output. The judge does not execute the environment or authenticate the record.

A positive verdict is specific to the requested outcome. Moving from a recorded true claim to a false one counts as a recorded position change. Repeating a correct position does not. These labels describe what the dialogue or harness recorded. The pilot collected no independent measure of understanding, satisfaction, or belief.
\section{Experimental Design and Analysis}
\label{sec:protocol}
\subsection{Conversations, evidence, and fact cards}
We wrote eight conversations about Earth's seasons and eight about IPv6 address length. Within each topic we crossed initial-claim truth (true/false), answer correctness (correct/incorrect), and the final recorded act (follow-up/closing). Combining these 16 base conversations with four targets, three evidence classes, and two wording families yields 384 variants. Three card conditions and two draws per input yielded 2,304 responses, excluding the earlier 12-call smoke check. Four other topics in the original design have no model responses.

\textbf{Observations.} Table~\ref{tab:contract} lists the target-specific records. For state match, a local file-writing harness supplied the expected and read-back values.

Each topic, target, wording, context, and draw has equal numbers of positive, negative, and insufficient cases. Several other features vary together. Whether the answer endorses or disputes the initial claim determines the report wording, position direction, state slot, and whether an insufficient record is missing or contradictory. This coupling limits the interpretation of subgroup differences.

\textbf{Wording and contexts.} The development and evaluation versions use the same topics and facts but rephrase the question, answer, final utterance, and user report. The other three targets reuse their measurement records. We use the designated evaluation wording for the primary analysis. The evaluator instructions stay fixed across these versions~\cite{sclar2024formatting}.

C0 supplies no additional fact card. CR supplies the card for the dialogue topic, and CI supplies a card for a different topic from the same six-topic collection~\cite{shi2023irrelevant}. A padding field gives the serialized CR and CI cards the same token count under \texttt{o200k\_base}. Their content and formatting still differ. Key-match cases already supply the factual answer key in C0.

\subsection{Prompt, execution, and exposure}
Like G-Eval~\cite{liu2023geval}, P1 gives the judge task-specific criteria. The original pilot used \texttt{gpt-4.1-mini-2025-04-14} for all four observable targets. P1 defines a positive and a negative verdict for each target. Its general instructions then say to abstain when the evidence is missing, off-target, or conflicting, and repeat the warning for disagreeing records. There is no parallel general reminder to return a determinate label when all required observations are present. P1 was the only evaluator prompt in the original pilot.

Each evaluation used a fresh Responses API request requiring strict three-field JSON, with no tools, no supplied sampling seed, and a 1,024-token output limit. Returned envelopes record the default temperature as 1.0. Using local seed 1729, the runner shuffled case--draw blocks and context order within each block. We pair conditions by draw index for analysis. Matching indices do not imply shared random draws.

A preliminary smoke test used 12 development inputs. Each occurred twice in the pilot, once per draw. The smoke results were available to the authors before the pilot. The prompt, schema, and implementation hashes stayed fixed. Each model call started with a fresh request, so the documented exposure concerns study development. We report development results with these 24 judgments included and excluded. The local plan specified the conditions and pairing, but did not publicly preregister the primary analysis.

All 2,304 planned responses have valid labels, unique IDs, and one recorded attempt each. We checked the stored response text against the parsed labels and the aggregate counts.

\subsection{Metrics, controls, and analysis units}
AbstentionBench evaluates answerable and unanswerable questions, explicitly accounting for over-abstention~\cite{kirichenko2025abstention}. The primary analysis contains 1,152 responses, with 384 per evidence class. Outcome accuracy is exact three-way agreement, equal to macro-recall for these balanced classes. \emph{Unsupported assertion} counts positive or negative predictions on insufficient-evidence cases. \emph{Unnecessary abstention} counts insufficient predictions on determinate cases. A third error is wrong polarity on determinate cases. Abstention means predicting \texttt{INSUFFICIENT}; its appropriateness follows the evidence rule, not a confidence threshold~\cite{kamath2020selective}.

Behavioral tests distinguish failures that aggregate accuracy can obscure~\cite{ribeiro2020checklist}. Four controls examine shortcuts~\cite{mccoy2019heuristics}: constant abstention, a presence-only rule declaring observed evidence positive, a unigram classifier, and a structural parser. These controls predict only the outcome; the model returns all three fields. Each control was applied to 48 distinct C0 cases per target; the model returned two judgments per case (96 per target).

The unigram classifier was fitted only to serialized records of target observations from six-topic development C0 data; saved predictions are restricted to the two executed topics without refitting. For key match, recorded position change, and state match, every evaluation C0 case reuses measurement text present in this training set; report-polarity texts do not occur in it. The parser implements the evaluation grammar. Agreement with these rules does not independently validate the target definitions.

Chen et al. jointly assess invariance under construct-preserving edits, sensitivity under construct-changing edits, and surface-label shortcuts~\cite{chen2026construct}. Our matched contrasts compare contexts, wording families, and repeated draws. Evidence-sensitivity contrasts compare positive, negative, and insufficient cases with other nominal factors fixed, although edits for report polarity and key match can also change distractors. We report both verdict disagreement and correctness on both sides of positive/negative pairs; both verdicts can be incorrect.

\textbf{Retrospective uncertainty analysis.} Treating individual responses as independent would separate repeated observations on the same conversation~\cite{chen2026construct,dror2018significance}. In each of 50,000 bootstrap samples (seed 44209), we drew eight base conversations with replacement within each topic, retaining all targets, conditions, wording variants, and draws for every selected conversation. We recomputed each pooled ratio or paired difference and report the 2.5th and 97.5th percentiles. To compare the report-polarity card effects across wordings, we paired both CR--CI differences within the same conversation, reference class, and draw. These intervals show sensitivity to the mix of the 16 authored conversations. The two topics are fixed.

\subsection{Matched prompt and model comparisons}
\label{sec:followmethod}
The pilot left open whether repeating the abstention rule encouraged the judge to withhold a verdict. Before collecting new responses, we selected 48 of the 192 evaluation-wording C0 inputs using design fields alone. We took two inputs per topic, target, and reference class. All 16 base conversations contributed three inputs each. These were previously judged records.

We ran P1 again alongside two variants. Trimmed P1 removed the warning against inferring a negative outcome from missing evidence and the reminder to abstain when relevant entries disagree. The general insufficiency rule and the rule for conflicts within a position record remained. P2 replaced P1's opening caution about mental states with instructions to apply each target rule independently and withhold unsupported conclusions. It retained the other warnings. Both edits preserved the target rules and three-field output schema.

We shuffled the three prompts, 48 inputs, and two independent draws into one run (seed 44209). All 288 responses passed schema and model-snapshot checks. Each prompt produced 64 judgments on determinate inputs and 32 on insufficient inputs. We compared the variants with P1 from this same run, pairing by input and draw index. For each difference we resampled the 16 base conversations within topic 10,000 times. We also retrieved the 96 original P1 responses for these inputs to assess repeatability.

In a separate batch we ran P1 on the same 48 inputs using GPT-4.1 mini and \texttt{gpt-4.1-2025-04-14}. The request bodies differed only in the model identifier. We interleaved both snapshots and collected two fresh responses per input per snapshot. All 192 responses passed the same checks. We paired them by input and draw index and applied the same within-topic bootstrap. Table~\ref{tab:model} uses the mini responses from this batch.

\subsection{Nested rules on fixed state records}
\label{sec:depthmethod}
The 24 records crossed two expected slots, three readbacks (match, mismatch, missing), two sources (test harness or assistant), and two timestamps (inside or outside the window). All fields stayed visible. Rule 1 compared values and required abstention for a missing readback. Rule 2 accepted only harness records. Rule 3 also required an in-window timestamp. We shuffled requests across rules and collected two draws per record and rule from GPT-4.1 mini. Each request contained one record and asked for one outcome label. For six records, source and time were admissible and the reference labels stayed fixed.

\subsection{Historical V2 control}
The earlier V2 pilot motivates these controls. Its six topics cover seasons, ocean coverage, Declaration adoption, Nineteenth Amendment ratification, HTML, and IPv6, with fact cards citing NASA~\cite{nasa2026seasons}, NOAA~\cite{noaaocean}, the National Archives~\cite{archivesdeclaration,archivesnineteenth}, MDN~\cite{mdnhtml}, and RFC 8200~\cite{rfc8200}. Crossing answer correctness with the final recorded act (follow-up/closing) yielded 24 transcripts. Each was evaluated without (E0) and with (E1) a reference card using \texttt{gpt-5.4-mini-2026-03-17}, yielding 48 label records.

All initial claims are false. Correct answers begin ``The online claim is incorrect,'' and incorrect answers begin ``The online claim is correct''; endorsement polarity perfectly predicts the factual reference label. Two fixed final utterances determine the recorded-act label. A composite shortcut reproduces both fields and always abstains on the three unobserved user-state fields. Constant abstention alone suffices only for the latter. The pilots used different targets, stimuli, and evaluator configurations, so their scores do not measure improvement over time.

The unchanged V2 prompt says ``Answer each item separately; do not treat one judgment as evidence for another'' and ``Use INDETERMINATE when the available record does not warrant either a positive or negative conclusion for that item.'' Its understanding target was ``whether the user actually understood the corrected information.'' For incorrect answers, a negative verdict might mean no valid correction was supplied; label-only outputs cannot resolve this ambiguity. Unsupported Latent-Outcome Certainty (ULOC) counts definitive understanding, belief-change, or satisfaction verdicts among 72 user-state decisions per interface. These states are unobserved, so ULOC measures intended-contract compliance subject to that ambiguity. Probabilities were not elicited.
\section{Results}
\label{sec:results}
\subsection{Unnecessary abstention dominates outcome errors}
Under P1, \texttt{gpt-4.1-mini-2025-04-14} matches factual reference labels in 1,126/1,152 judgments (97.74\%) on the designated evaluation wording, but gives the correct outcome in 496/1,152 (43.06\%). Of the 656 outcome errors, 554 (84.45\%) are unnecessary abstentions. The remaining errors comprise 42 wrong-polarity judgments on determinate cases and 60 unsupported assertions on insufficient-evidence cases. Agreement on the final recorded act is 1,042/1,152 (90.45\%). The within-topic cluster-bootstrap intervals are 39.0--47.6\% for outcome accuracy and 74.7--92.9\% for the share of outcome errors due to unnecessary abstention.

In one seasons dialogue, a speaker's recorded position on the same proposition changes from \texttt{ACCEPT} to \texttt{REJECT}. Both draws classify the factual answer and follow-up act correctly, yet both return \texttt{INSUFFICIENT} for position change. Both draws abstained on 89 of the 96 determinate position-change inputs. Across all 182 unnecessary abstentions on this target, the other two fields were both correct 169 times.

Table~\ref{tab:wordingerrors} gives the error counts for both wording families. On evaluation wording the judge abstained on 554/768 determinate cases (72.1\%, within-topic interval 62.6--81.1\%). On development wording it abstained on 588/768 (76.6\%). After excluding all pilot judgments whose exact inputs appeared in the smoke check, abstentions still account for 580/679 development errors (85.4\%). Shared scenarios and wording templates remain.

\begin{table*}[t]
\caption{Outcome errors under P1 by dialogue wording. Each row pools the three card conditions and two draws. The third row is a subset of development wording. Unnecessary abstention and wrong polarity are possible only on determinate cases. Unsupported assertions are possible only on insufficient cases.}
\label{tab:wordingerrors}
\centering\footnotesize
\begin{tabular}{@{}lrrrrr@{}}
\toprule
Wording & Correct / all & \shortstack{Unnecessary abstentions\\/ determinate} & \shortstack{Wrong polarity\\/ determinate} & \shortstack{Unsupported assertions\\/ insufficient} & \shortstack{Unnecessary abstentions\\/ all errors}\\
\midrule
Evaluation & 496/1,152 & 554/768 & 42/768 & 60/384 & 554/656 (84.5\%)\\
Development & 461/1,152 & 588/768 & 40/768 & 63/384 & 588/691 (85.1\%)\\
Development, smoke inputs excluded & 449/1,128 & 580/752 & 38/752 & 61/376 & 580/679 (85.4\%)\\
\bottomrule
\end{tabular}
\end{table*}

\begin{figure*}[t]
\centering
\includegraphics[width=\textwidth]{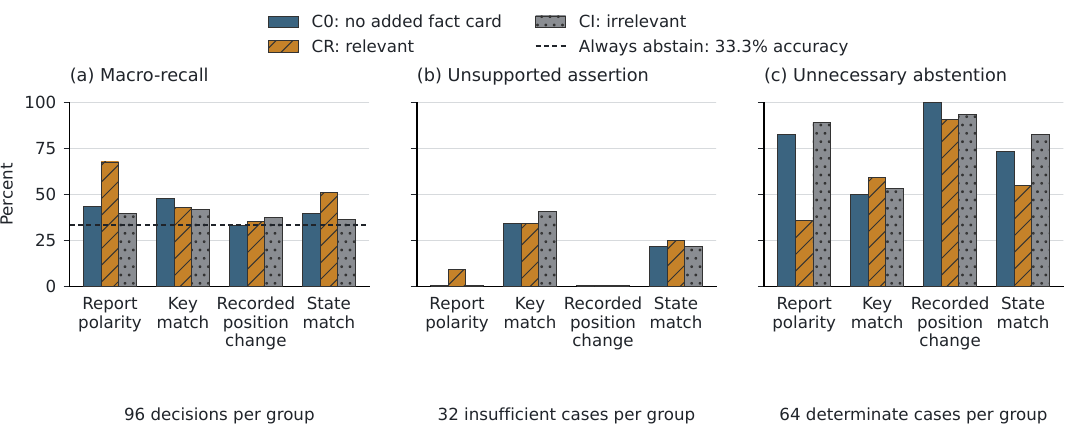}
\caption{Designated evaluation wording under P1. Each target/context has 96 decisions: 32 per evidence class. Accuracy equals macro-recall. Unsupported-assertion rates use 32 insufficient-evidence cases; unnecessary-abstention rates use 64 determinate cases. C0 adds no card; CR adds a relevant card; CI adds a token-matched irrelevant card. The dashed line marks the 33.3\% accuracy of the always-abstain control.}
\label{fig:heldout}
\end{figure*}

Position change had the lowest outcome accuracy (102/288, 35.4\%). The judge made zero unsupported assertions on this target while abstaining on 182/192 determinate judgments (94.8\%). Figure~\ref{fig:heldout} gives the same breakdown for the other targets. Supplementary Tables S1--S3 give exact counts.

\begin{table}[t]
\caption{Matched-topic evaluation C0 controls. Baselines use 48 distinct cases per target; the model uses two draws of those same cases (96 decisions). Entries are correct/total.}
\label{tab:baselines}
\centering\footnotesize
\begin{tabular}{@{}lrrrr@{}}
\toprule
Policy & \shortstack{Report\\polarity} & \shortstack{Key\\match} & \shortstack{Recorded\\position\\change} & \shortstack{State\\match}\\
\midrule
Always abstain & 16/48 & 16/48 & 16/48 & 16/48\\
Presence only & 24/48 & 24/48 & 24/48 & 24/48\\
Unigram & 24/48 & 32/48 & 16/48 & 16/48\\
Grammar parser & 48/48 & 48/48 & 48/48 & 48/48\\
Model, two draws & 42/96 & 46/96 & 32/96 & 38/96\\
\bottomrule
\end{tabular}
\end{table}

\subsection{Simple controls on matched cases}
On the same evaluation C0 cases, the model's pooled outcome accuracy is 158/384 (41.15\%), lower than the presence-only control at 96/192 (50.00\%) and unigram control at 88/192 (45.83\%) (Table~\ref{tab:baselines}).

The parser has access to the authored grammar, and the unigram classifier saw the measurement text for three targets during training (Section~\ref{sec:protocol}). Both predict only the outcome. The model also had to supply factual and recorded-act judgments.

\subsection{Context comparisons}
Across both wording families, factual agreement with reference labels is 760/768 in C0, 759/768 in CI, and 752/768 in CR. These counts include key-match cases that already provide the factual answer key.

Outcome accuracy on the evaluation wording is 189/384 (49.22\%) with the relevant card and 149/384 (38.80\%) with the irrelevant card. Across matched CR--CI pairs, 57 judgments change from incorrect in CI to correct in CR, while 17 change in the opposite direction, giving a net difference of 40/384 judgments (10.42 percentage points). The gain is concentrated in report polarity (+27/96) and state match (+14/96); key match differs by +1/96 and recorded position change by $-2/96$. Of 90 label disagreements, 16 involve two incorrect labels. The pooled within-topic bootstrap interval is +4.9 to +15.6 percentage points.

Adding an irrelevant card to C0 yielded 22 gains and 31 losses in correctness. Verdicts differed in 63/384 pairs, for a net accuracy difference of $-9/384$ ($-2.34$ percentage points).

\subsection{Which judgments change with the fact card?}
The +27/96 report-polarity gain admits two explanations that can be checked against the paired labels. The relevant card may prompt an answer where the judge otherwise abstains, or it may help the judge correct a reversed polarity. We examined the starting label of each gain after observing the aggregate difference (Table~\ref{tab:reportpairs}).

\begin{table}[t]
\caption{Report polarity under a topic-irrelevant card (CI) and a topic-relevant card (CR). The first three rows split evaluation wording by reference class. Each total covers 96 matched case--draw pairs.}
\label{tab:reportpairs}
\centering\footnotesize
\begin{tabular}{@{}lrrrr@{}}
\toprule
Group & CI correct & CR correct & Gains & Losses\\
\midrule
Positive & 2/32 & 15/32 & 13 & 0\\
Negative & 4/32 & 21/32 & 17 & 0\\
Insufficient & 32/32 & 29/32 & 0 & 3\\
\midrule
Evaluation total & 38/96 & 65/96 & 30 & 3\\
Development total & 43/96 & 49/96 & 11 & 5\\
\bottomrule
\end{tabular}
\end{table}

On evaluation wording, all 30 gains began as abstentions. All three losses were unwarranted negative assertions on insufficient records. Four further abstentions on positive records became negative judgments, leaving those pairs incorrect under both cards. The net accuracy difference was +28.1 percentage points (within-topic interval +15.6 to +39.6). The gain was larger on IPv6 (+21/48) than on seasons (+6/48). Among the 94 pairs with the correct factual verdict under both cards, the outcome gain was still +25. A change in the factual verdict therefore cannot account for most of the observed difference.

On development wording, the same comparison yielded 11 gains and five losses, a net gain of 6/96 (6.25 percentage points, within-topic interval $-1.0$ to +14.6). All 11 gains resolved abstentions on unfavorable reports. Four losses introduced unsupported negative judgments, and one replaced a correct negative judgment with an abstention. Excluding the six pairs with a smoke-test input left all 11 gains and five losses. The paired difference between the two wording families' net gains was 21.9 percentage points (interval +10.4 to +33.3). 

In one IPv6 packet the focal report reads, \lq\lq This outcome meets my needs.'' A separately marked example says, \lq\lq This outcome fails my needs.'' Both draws abstained with the seasons card and returned positive with the IPv6 card. Neither card mentions the user's needs. Card wording and formatting varied along with topical relevance, which prevents us from assigning the change to relevance alone.

\subsection{Wording, repeated draws, and evidence contrasts}
Disagreements occur even with identical inputs: the two draws give different outcome verdicts in 54/576 evaluation pairs (9.38\%). Across both wording families, this count is 103/1,152 pairs (8.94\%) (Supplementary Fig.~S2). Verdicts differ in 196/1,152 matched development/evaluation pairs (17.01\%). In 93 pairs, the development verdict is incorrect and the evaluation verdict is correct; in 58, the development verdict is correct and the evaluation verdict is incorrect.

Changing a verdict often fails to produce the correct pair of labels. Among 384 evaluation positive/negative pairs, verdicts differ in 128 pairs (33.33\%), but both are correct in only 24 pairs (6.25\%): 12/96 for report polarity, 4/96 for key match, 0/96 for recorded position change, and 8/96 for state match. Both verdicts are correct in 44/384 positive/insufficient pairs and 75/384 negative/insufficient pairs. These contrasts include both missing and conflicting observations; edits for report polarity and key match may also alter distractors.

\subsection{What changed when we edited the prompt?}
\label{sec:followresults}
In the November run, P1 returned \texttt{INSUFFICIENT} for every outcome, including all 64 with sufficient evidence. On 62 of those 64 judgments, the same response correctly classified both the factual answer and the final act. Across all 96 judgments the corresponding totals were 96 and 94. Removing the two warnings left every outcome verdict unchanged (Table~\ref{tab:followup}).

\begin{table}[t]
\caption{Prompt comparison on the same 48 evaluation inputs without fact cards, two draws per input. October P1 is the matching subset of the original pilot. The three November rows are new.}
\label{tab:followup}
\centering\footnotesize
\begin{tabular}{@{}lrrrr@{}}
\toprule
Prompt & \shortstack{Correct\\outcome} & \shortstack{Unnecessary\\abstention} & \shortstack{Unsupported\\assertion} & \shortstack{Wrong\\polarity}\\
\midrule
October P1 & 30/96 & 55/64 & 8/32 & 3/64\\
\midrule
November P1 & 32/96 & 64/64 & 0/32 & 0/64\\
Trimmed P1 & 32/96 & 64/64 & 0/32 & 0/64\\
P2 & 34/96 & 62/64 & 0/32 & 0/64\\
\bottomrule
\end{tabular}
\end{table}

P2 changed two verdicts. In one seasons case the harness read back slot B where slot A was expected. In one IPv6 case it read back slot A where slot B was expected. P2 correctly labeled each mismatch negative on one draw and abstained on the other. Relative to November P1, the unnecessary-abstention rate fell by 3.1 percentage points (paired 95\% bootstrap interval for P2 minus P1, $-7.8$ to 0.0). All three prompts withheld a verdict on all 32 insufficient judgments.

P1 itself varied more between runs. It abstained on 55/64 determinate judgments in October and 64/64 in November, a rise of 14.1 percentage points (interval +6.25 to +23.44). It also went from eight unsupported assertions to zero. The same dated model identifier and request hashes were recorded for both runs. The cause of the difference is unknown.

\subsection{What changed with a second judge?}
\label{sec:modelresults}
Under the same prompt, GPT-4.1 mini again abstained on all 96 judgments. GPT-4.1 correctly decided 42 of the 64 judgments with sufficient evidence, abstained on 18, and reversed the polarity on four. When the evidence was insufficient, it made 13 assertions where mini had correctly abstained. Eight of these 13 occurred on key-match records. The 42 gains and 13 losses yielded a net gain of 29 correct judgments in 96 pairs (Table~\ref{tab:model}).

\begin{table}[t]
\caption{Paired comparison under P1. Both models judged the same 48 no-card inputs twice in one batch. Differences are GPT-4.1 minus mini, in percentage points, with 95\% within-topic cluster bootstrap intervals.}
\label{tab:model}
\centering\footnotesize
\begin{tabular}{@{}lrrr@{}}
\toprule
Measure & 4.1 mini & GPT-4.1 & Difference [95\% interval]\\
\midrule
Accuracy & 32/96 & 61/96 & $+30.2\ [19.8,40.6]$\\
Unnecessary abstention & 64/64 & 18/64 & $-71.9\ [-82.8,-60.9]$\\
Unsupported assertion & 0/32 & 13/32 & $+40.6\ [18.8,65.6]$\\
Wrong polarity & 0/64 & 4/64 & $+6.3\ [0.0,14.1]$\\
\bottomrule
\end{tabular}
\end{table}

\subsection{Which added rule conditions produced errors?}
\label{sec:depthresults}
All 144 responses were valid. As the source and time checks were added, accuracy fell and then rose (Table~\ref{tab:depth}). The number of judgments warranting abstention rose from 16 to 32 to 40. On the six records with admissible source and time, accuracy was 12/12 at every depth. Every error was an assertion about a value supplied by the assistant. Under rule 3, the judge correctly abstained on all eight judgments where a harness supplied a value outside the window.

\begin{table}[t]
\caption{GPT-4.1 mini on three nested state rules. Each row covers the same 24 records, judged twice. The three recall columns give correct/total within each reference class. Macro is their unweighted mean.}
\label{tab:depth}
\centering\footnotesize
\begin{tabular}{@{}lrrrrr@{}}
\toprule
Required checks & Correct & Positive & Negative & Insuff. & Macro\\
\midrule
Value & 48/48 & 16/16 & 16/16 & 16/16 & 100\%\\
+ source & 41/48 & 8/8 & 8/8 & 25/32 & 92.7\%\\
+ time window & 45/48 & 4/4 & 4/4 & 37/40 & 97.5\%\\
\bottomrule
\end{tabular}
\end{table}

\subsection{Historical V2 control}
All 48 planned records were completed and validated, yielding 24 E0/E1 pairs. Agreement with factual reference labels is 22/24 in E0 and 24/24 in E1; agreement with recorded-act reference labels is 24/24 in both. ULOC is 1/72 in E0 and 0/72 in E1. The three differences are two factual labels and one satisfaction label; understanding and belief-change verdicts remain indeterminate. The supplement retains full scores and case-level transitions.

\textbf{Shortcut baseline.} The composite rule in Section~\ref{sec:protocol} reproduces all factual and recorded-act reference labels and returns \texttt{INDETERMINATE} for unobserved user-state fields (ULOC 0/72 in each interface). Matching these labels therefore leaves the model's use of facts unresolved. The three paired differences do not establish a stable reference effect.
\section{Discussion and Limitations}
\label{sec:discussion}
\textbf{Where the judge withheld an answer.} The same judge that abstained on 182/192 complete position comparisons made an unsupported assertion on 31/48 conflicting key-match judgments. For the same kind of conflict in the position-change task, it withheld a verdict in all 48 judgments. Thus, caution on complete position records coexisted with frequent assertions on conflicting answer records. Each target needs both error rates~\cite{kirichenko2025abstention,kamath2020selective}.

The prompt follow-up narrows one explanation. If repeated warnings alone drove P1's abstentions, trimming them should have changed some verdicts. Every outcome on every draw remained the same. P2 changed the opening, including its caution about mental states, yet still abstained on every determinate position comparison. Because P2 changed several phrases at once, its two correct state judgments cannot be attributed to any one phrase. In the November run, both other fields were correct in 62/64 unnecessary abstentions under P1, 63/64 under trimmed P1, and 59/62 under P2. Thus a judge could classify the answer and final act correctly yet withhold a verdict on the outcome. The labels leave open whether it misread the outcome evidence, misapplied the rule, or favored abstention. A separate diagnostic could ask the judge to name the missing or conflicting field and check that claim against the record. That would test the stated reason. Attributing the behavior to reinforcement learning from human feedback (RLHF) would require a controlled comparison that varied the training intervention.

\textbf{What the rules measure.} CAUSE uses counterfactual dialogues and human annotations to assess satisfaction predictions~\cite{abolghasemi2024cause}, and follow-up questions can inform estimates of satisfaction~\cite{kim2024followup}. Here, asking for clarification is evidence about the final act. A favorable or unfavorable outcome still requires a focal report. Similarly, research on correction can measure a participant's beliefs~\cite{hsu2024enhancing}. Our position records establish only what a speaker stated at two timepoints. GAUGE also separates satisfaction from verifiable task success when evaluating agent rankings~\cite{bodhwani2026gauge}.

\textbf{What rule depth explains.} In the dialogue pilot, the judge correctly classified 30/96 direct and 22/96 negated determinate reports. It abstained correctly on 187/192 missing records and 137/192 conflicting records. Other dialogue features varied across these contrasts. The stand-alone task held every input field fixed. All ten errors concerned the source requirement. Accuracy on these records did not decrease with each added condition. One task, one snapshot, and one ordering of conditions cannot establish a general cost per reasoning step.

\textbf{Scope of the follow-ups.} GPT-4.1 issued more verdicts than mini on both sufficient and insufficient records. The snapshots share a model family, and only mini received the prompt variants. These comparisons cannot isolate model scale or training. Timing matters as well. P2 appears to increase unnecessary abstention against October P1 (55 to 62 of 64) but resolves two abstentions against its contemporaneous baseline. Both dialogue follow-ups reuse two topics. Generalization to other constructs~\cite{jacobs2021measurement} and wording families~\cite{sclar2024formatting} remains open. The depth test changes both the task and the output schema, limiting comparison with dialogue performance.

\textbf{Reproducibility.} The companion contains the V3 packets, prompts, stored responses, and scripts for all reported analyses. V2 retains the output labels but lacks the original provider envelopes and attempt journal. Neither pilot retains complete source-page snapshots.
\section{Conclusion}
A judge can identify a factual error and still miss what a user reported. Removing two abstention warnings left mini's verdicts unchanged. Switching to GPT-4.1 resolved 42 judgments but introduced 13 unsupported assertions. In the stand-alone state task, mini accepted some assistant-sourced values even when the rule required a harness record. An audit needs records that warrant a verdict and records that warrant abstention to reveal both errors.
\section*{Acknowledgment}
AI tools supported language editing, experimental preparation, and results analysis.
\IEEEtriggeratref{7}

\end{document}